%% file: main.tex
\documentclass[letterpaper]{article} %
\usepackage[preprint]{aaai2027}
\usepackage[hyphens]{url}  %
\usepackage{graphicx} %
\usepackage{natbib}  %
\usepackage{caption} %
\usepackage{algorithm}
\usepackage{algorithmic}
\usepackage{booktabs}
\usepackage{amsmath}
\usepackage{pifont}      %
\usepackage{colortbl}    %
\definecolor{poolA}{HTML}{E0D6F4}
\definecolor{poolB}{HTML}{DFEAF8}
\definecolor{poolAll}{HTML}{EEEEEE}
\definecolor{okc}{HTML}{1F9E89}
\definecolor{noc}{HTML}{D6564A}
\definecolor{oursrow}{HTML}{F0EDF7}

\newcommand{\prio}[3]{} %
\newcommand{\fid}[1]{} %
\newcommand{\litnote}[1]{} %

\input{math_commands.tex}

\input{header}  %

\title{\ours: Do Routers Adapt \\ to Different Model Pools in Agentic Coding?}
\author{
    Jiarui Yan,
    Gaokai Zhang,
    Shubham Gandhi,
    Carolyn Ros\'e,
    Daniel Fried,
    Yiqing Xie
}
\affiliations{
    Language Technologies Institute, School of Computer Science, Carnegie Mellon University\\
    jerryy2@andrew.cmu.edu
}

\copyrighttext{Accepted at the AAAI 2027 Workshop on Agentic Software Engineering (AgenticSE), non-archival.}

\begin{document}

\maketitle

\input{sections/abstract}
\input{sections/intro}
\input{sections/related}
\input{sections/method}

\input{sections/setup}
\input{sections/results}
\input{sections/conclusion}

\bibliography{bibliography}

\clearpage
\appendix
\input{sections/appendix_short}

\end{document}

%% file: math_commands.tex
\usepackage{amsmath,amsfonts,bm}

\def\eqref#1{equation~\ref{#1}}

\def\1{\bm{1}}

\DeclareMathAlphabet{\mathsfit}{\encodingdefault}{\sfdefault}{m}{sl}
\SetMathAlphabet{\mathsfit}{bold}{\encodingdefault}{\sfdefault}{bx}{n}

%% file: header.tex
\usepackage{xcolor}
\usepackage{xspace}

\newcommand{\ours}{\textsc{RouteMatrix}\xspace}

\newcommand{\cmark}{\ding{51}}
\newcommand{\xmark}{\ding{55}}

\definecolor{midnightgreen}{rgb}{0.0, 0.29, 0.33}

\definecolor{codegreen}{rgb}{0,0.6,0}
\definecolor{prevcitegreen}{rgb}{0.0, 0.42, 0.24} %
\definecolor{citegreen}{rgb}{0.0, 0.42, 0.24} %
\definecolor{codegray}{rgb}{0.5,0.5,0.5}
\definecolor{codepurple}{rgb}{0.58,0,0.82}
\definecolor{backcolour}{rgb}{0.95,0.95,0.92}

\definecolor{midnightblue}{rgb}{0.11, 0.11, 0.6} %

%% file: sections/abstract.tex
\begin{abstract}
Model routers promise the accuracy of the strongest model at a fraction of its cost, which matters for coding agents, where every task takes many model calls.
Existing router benchmarks, however, use a single fixed model pool and mostly single-turn queries, so it is unclear how much of a router's result comes from the router and how much from the pool.
We introduce \ours, which treats the model pool as an experimental variable.
It evaluates 28 routers on 19 model pools over SWE-bench Verified and Terminal-Bench 2 using real agent runs, reports both tasks solved and cost, and selects every router and baseline on training tasks.
Our findings are:
(1) a router's rank changes from one model pool to another but hardly from one task pool to another;
(2) switching away from the pool's best model loses tasks, so routers solve fewer tasks than the best model at no lower cost;
(3) routers learn how often to use each model, not which task needs which model; and
(4) a larger pool helps a router only when the added model is stronger than every model already in it.
In short, a router's result belongs to the pool it is measured on.
We release the code and all agent runs.
\end{abstract}

%% file: sections/intro.tex
\section{Introduction}
\label{sec:intro}

Coding agents make many model calls per task, and input tokens account for most of their cost~\citep{a2604_22750}.
Routers aim to lower this cost by sending each task to a suitable model, and the room for savings is large.
With four OpenAI models on SWE-bench Verified, picking in hindsight the cheapest model that solves each task would solve 89\% of the tasks at less than half the cost of the best model, which solves 78\%.

Whether routers realize these savings depends on what they can choose from, yet existing router benchmarks either fix a single model pool or let each router bring its own (Table~\ref{tab:related-benchmarks}).
Most evidence also comes from single-turn questions, where a wrong pick wastes one call; in an agentic task, it wastes an entire run.
\emph{How much do routers actually gain on agentic coding, and how much of the answer depends on the model pool?}

\begin{figure}[t]
\centering
\includegraphics[width=\columnwidth]{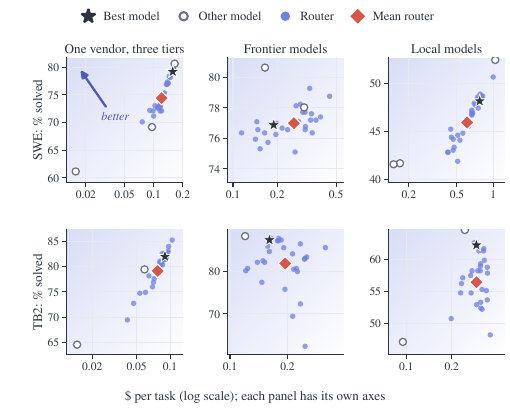}
\caption{A router does not work in every model pool. Routers in three model pools, tasks solved against cost; each panel has its own axes.}
\label{fig:motivation}
\end{figure}

\paragraph{A router does not work in every model pool.}
Within one vendor's three tiers, routers trade tasks for money in a predictable way: they fall on a line between the cheapest model and the best one (Figure~\ref{fig:motivation}, left).
Among frontier or local models, the same routers solve fewer tasks than the best model while paying about as much or more (Figure~\ref{fig:motivation}, middle and right).
Whether a router looks useful therefore depends on the pool it is tested in, which a single-pool benchmark cannot reveal.

\begin{figure}[t]
\centering
\includegraphics[width=\columnwidth]{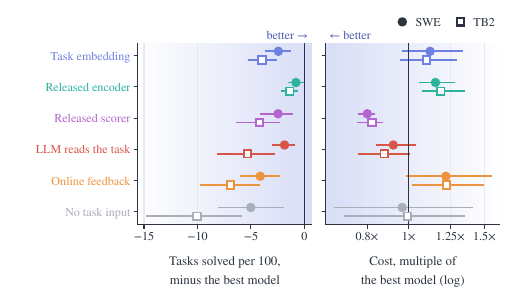}
\caption{Richer input does not help much. Routers grouped by what they read, against the best model of each pool.}
\label{fig:input}
\end{figure}

\paragraph{Richer input does not help much.}
Routers differ widely in what they read, from nothing at all to task embeddings trained on our runs.
Yet every group solves fewer tasks than the best model, and routers trained on our runs solve about as many tasks as released scorers that never saw them, at a higher cost (Figure~\ref{fig:input}).

We introduce \ours, a table of real agent runs for every task and model, which lets us score 28 routers on 19 model pools of SWE-bench Verified and Terminal-Bench 2 with the same tasks, splits, and cost accounting.

Our results show that a router's result belongs to its pool (Section~\ref{sec:findings-pools}), and that routers fall short of the best model because they learn how often to use each model rather than which task needs which model (Sections~\ref{sec:findings-switch} and~\ref{sec:findings-mix}).

\paragraph{Contributions.}
\textbf{A multi-pool benchmark.} A router-by-pool table for agentic coding, with both tasks solved and cost.
\textbf{An evaluation protocol.} Routers and baselines chosen on training tasks and scored on other tasks, over repeated random splits.
\textbf{An account of router failure.} Task-level evidence that routers lose tasks when they leave the best model, pick models by usage share rather than by task, and gain nothing from added models that are not stronger.

%% file: sections/related.tex
\section{Related Work}
\label{sec:related}

\input{tables/related_benchmarks}

\paragraph{Agentic router benchmarks.}
Existing router benchmarks evaluate on one pool, on a few separate pools, or on a pool that each router chooses for itself, and most use single-turn queries (Table~\ref{tab:related-benchmarks}).
Mo' Models, Mo' Problems varies how pools are built, but on science questions, with a single router and without cost~\citep{a2609_17306}; CodeRouterBench and TwinRouterBench target coding agents but use one pool each~\citep{a2606_22902,a2605_18859}.
In contrast, we vary the pool on agentic tasks across 28 routers and compare each router with the best model of each pool, \emph{which lets us measure how router rankings change across pools in both tasks solved and cost}.
Appendix~\ref{app:related} discusses routing methods, dynamic classifier selection, and evaluation reliability.

%% file: tables/related_benchmarks.tex
\begin{table}[t]
\centering\scriptsize
\setlength{\tabcolsep}{3pt}
\caption{Prior router benchmarks fix one model pool or a few. \ours: 19 model pools $\times$ 13 task pools.}
\label{tab:related-benchmarks}
\begin{tabular}{@{}lcccc@{}}
\toprule
Benchmark & Agentic & Cost & Pools & Routers \\
\midrule
RouterBench~\citep{a2403_12031} & no & yes & 1 & 3 \\
RouterEval~\citep{a2503_10657} & no & no & 15, averaged & 5 \\
RouterArena~\citep{a2510_00202} & no & yes & 1 per router & 12 \\
LLMRouterBench~\citep{a2601_07206} & static & yes & 2 & 10 \\
xRouteBench~\citep{a2608_06867} & partly & yes & 1 & 16+ \\
EmbedLLM~\citep{a2410_02223} & no & no & 1 & -- \\
Routing Plateau~\citep{a2606_07587} & no & yes & 5 & 21 \\
Mo' Models~\citep{a2609_17306} & no & no & 8 rules & 1 \\
CodeRouterBench~\citep{a2606_22902} & partly & partly & 1 & 12+ \\
TwinRouterBench~\citep{a2605_18859} & yes & yes & 1 & 5 \\
RouteJudge~\citep{a2606_18774} & no & yes & 1 & 19 \\
\midrule
\ours & yes & yes & 247 & 28 \\
\bottomrule
\end{tabular}
\end{table}

%% file: sections/method.tex
\section{The \ours Benchmark}
\label{sec:method}

\ours evaluates any router on any model pool using a single table of real agent runs on SWE-bench Verified (SWE) and Terminal-Bench 2 (TB2).

\paragraph{Evaluation setting.}
A \emph{router} assigns each task to one model from a \emph{model pool}, and the agent then solves the whole task with that model.
Because every model has run every task once, we score a router by looking up the saved runs of the models it picks, so new routers and pools need no new runs.
Each router is fit on training tasks using only the outcomes and costs of its pool's models, and is compared with the pool's \emph{best model}, the model that solves the most training tasks (the cheaper one on a tie).
A \emph{task pool} is a subset of the tasks, such as the hard ones.
We split each benchmark at random into 20\% training and 80\% test tasks (24/96 on SWE, 14/55 on TB2) ten times, use the same splits for every router and pool, and report averages over the test tasks of all ten splits.

\subsection{Tasks and Task Pools}
\label{sec:tasks}
SWE contains 120 SWE-bench Verified tasks, grouped by rated difficulty and public solve rate into 50 hard, 50 medium, and 20 easy tasks.
TB2 contains the 69 Terminal-Bench 2 tasks whose reference solutions pass in our containers and that have clean runs for all models.
Task pools split the tasks by properties known before any run (Table~\ref{tab:pools} in Appendix~\ref{app:pools}).
An SWE task is a code change to a Python repository, checked by its tests, whereas a TB2 task is a terminal job, such as system administration, security, data processing, or machine learning, checked by a script in the container.

\subsection{Model Pools}
\label{sec:pools}
The table covers 28 models on SWE and 25 on TB2, from which we build 19 model pools per benchmark.
Most pools contain three or four models and reflect a choice that real users face.
The five main pools model a team with a single vendor contract (OpenAI), one that wants the strongest models (frontier), one that avoids closed models (open-weight), one on a tight budget (budget), and one that serves models on its own GPUs (local).
The remaining pools cover a strong model paired with budget models, the classic two-tier routing setup; three two-model pools, the smallest routing problem; three six-model pools, which show what a larger menu adds; and two random pools, which check that no pool rule drives the results.

\input{tables/main_table}

\begin{figure*}[t]
\centering
\includegraphics[width=\textwidth]{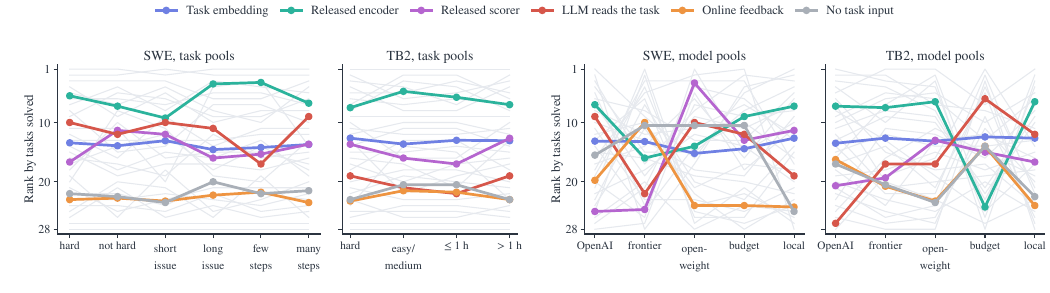}
\caption{Router ranks hold across task pools but change across model pools. Rank of each router by tasks solved; colored lines are the mean rank of each router group. Left: task pools. Right: the five main model pools.}
\label{fig:rank}
\end{figure*}

%% file: tables/main_table.tex
\begin{table*}[!tp]
\centering\scriptsize
\setlength{\tabcolsep}{2pt}
\setlength{\aboverulesep}{0pt}
\setlength{\belowrulesep}{0pt}
\caption{The best router changes from one model pool or task pool to the next. Each column ranks the 28 routers in one pool by \% of test tasks solved (ties: lower cost); cells give \% tasks solved and \$ per task, means over 10 random 20\%/80\% train/test splits, test tasks only. Best model: the model that solves the most training tasks (ties: the cheaper one), picked again on each split. Task-pool columns are means over the 19 model pools.}
\label{tab:main}
\begin{tabular}{l>{\columncolor{poolA}}l>{\columncolor{poolA}\raggedleft\arraybackslash}p{1.3em}>{\columncolor{poolA}\raggedleft\arraybackslash}p{1.8em}>{\columncolor{poolB}}l>{\columncolor{poolB}\raggedleft\arraybackslash}p{1.3em}>{\columncolor{poolB}\raggedleft\arraybackslash}p{1.8em}>{\columncolor{poolA}}l>{\columncolor{poolA}\raggedleft\arraybackslash}p{1.3em}>{\columncolor{poolA}\raggedleft\arraybackslash}p{1.8em}>{\columncolor{poolB}}l>{\columncolor{poolB}\raggedleft\arraybackslash}p{1.3em}>{\columncolor{poolB}\raggedleft\arraybackslash}p{1.8em}>{\columncolor{poolA}}l>{\columncolor{poolA}\raggedleft\arraybackslash}p{1.3em}>{\columncolor{poolA}\raggedleft\arraybackslash}p{1.8em}}
\toprule
 & \multicolumn{9}{c}{\textit{Model pools, all tasks}} & \multicolumn{6}{c}{\textit{Task pools, 19 model pools}} \\
\midrule
\multicolumn{16}{l}{\textbf{SWE-bench Verified (120 tasks)}} \\
 & \multicolumn{3}{>{\columncolor{poolA}}c}{OpenAI} & \multicolumn{3}{>{\columncolor{poolB}}c}{Open-weight} & \multicolumn{3}{>{\columncolor{poolA}}c}{Local} & \multicolumn{3}{>{\columncolor{poolB}}c}{hard tasks (50)} & \multicolumn{3}{>{\columncolor{poolA}}c}{easy tasks (20)} \\
 & \multicolumn{3}{>{\columncolor{poolA}}c}{\textit{best: GPT-6.1 Sol}} & \multicolumn{3}{>{\columncolor{poolB}}c}{\textit{best: DeepSeek V4 Pro}} & \multicolumn{3}{>{\columncolor{poolA}}c}{\textit{best: Qwen3.5-122B}} & \multicolumn{3}{>{\columncolor{poolB}}c}{} & \multicolumn{3}{>{\columncolor{poolA}}c}{} \\
\# & Router & \% & \$ & Router & \% & \$ & Router & \% & \$ & Router & \% & \$ & Router & \% & \$ \\
\cmidrule{1-16}
 & Oracle & 89 & 0.09 & Oracle & 91 & 0.34 & Oracle & 65 & 0.19 & Oracle & 76 & 0.19 & Oracle & 99 & 0.03 \\
 & Best model & 78 & 0.21 & Best model & 77 & 0.59 & Best model & 48 & 0.77 & Best model & 57 & 0.34 & Best model & 95 & 0.14 \\
\cmidrule{1-16}
1 & RouteFM & 79 & 0.25 & EloRouter & 78 & 0.30 & RouteFM & 51 & 1.00 & RouteFM & 57 & 0.52 & Avengers-Pro-rel. & 96 & 0.17 \\
2 & UniRoute & 78 & 0.25 & RouteLLM-BERT & 78 & 0.48 & SW & 49 & 0.74 & CARROT & 56 & 0.32 & Arch-Router & 95 & 0.13 \\
3 & SaveRouter & 78 & 0.25 & Avengers-Pro-rel. & 77 & 0.38 & RF & 49 & 0.78 & SaveRouter & 56 & 0.38 & SaveRouter & 95 & 0.16 \\
\multicolumn{1}{c}{\raisebox{.3ex}{$\cdot\!\cdot\!\cdot$}} & & & & & & & & & & & & & & & \\[-.6ex]
28 & RouterDC & 72 & 0.22 & RouterDC & 69 & 0.90 & LinUCB & 42 & 0.51 & EloRouter & 47 & 0.33 & SVM & 93 & 0.18 \\
\midrule
\multicolumn{16}{l}{\textbf{Terminal-Bench 2 (69 tasks)}} \\
 & \multicolumn{3}{>{\columncolor{poolA}}c}{OpenAI} & \multicolumn{3}{>{\columncolor{poolB}}c}{Open-weight} & \multicolumn{3}{>{\columncolor{poolA}}c}{Local} & \multicolumn{3}{>{\columncolor{poolB}}c}{hard tasks (22)} & \multicolumn{3}{>{\columncolor{poolA}}c}{easy tasks (47)} \\
 & \multicolumn{3}{>{\columncolor{poolA}}c}{\textit{best: GPT-6.1 Sol}} & \multicolumn{3}{>{\columncolor{poolB}}c}{\textit{best: Kimi K3}} & \multicolumn{3}{>{\columncolor{poolA}}c}{\textit{best: Qwen3.8-27B}} & \multicolumn{3}{>{\columncolor{poolB}}c}{} & \multicolumn{3}{>{\columncolor{poolA}}c}{} \\
\# & Router & \% & \$ & Router & \% & \$ & Router & \% & \$ & Router & \% & \$ & Router & \% & \$ \\
\cmidrule{1-16}
 & Oracle & 91 & 0.04 & Oracle & 88 & 0.24 & Oracle & 74 & 0.12 & Oracle & 77 & 0.16 & Oracle & 93 & 0.07 \\
 & Best model & 82 & 0.09 & Best model & 84 & 0.49 & Best model & 62 & 0.29 & Best model & 65 & 0.27 & Best model & 83 & 0.15 \\
\cmidrule{1-16}
1 & SaveRouter & 83 & 0.10 & SW & 84 & 0.48 & UniRoute & 63 & 0.28 & UniRoute & 65 & 0.30 & OmniRouter & 82 & 0.15 \\
2 & RF & 83 & 0.10 & LogReg & 84 & 0.49 & Avengers-Pro & 62 & 0.29 & SW & 64 & 0.32 & SW & 82 & 0.17 \\
3 & GraphRouter & 83 & 0.13 & UniRoute & 84 & 0.49 & RouteFM & 62 & 0.33 & LogReg & 64 & 0.32 & UniRoute & 82 & 0.17 \\
\multicolumn{1}{c}{\raisebox{.3ex}{$\cdot\!\cdot\!\cdot$}} & & & & & & & & & & & & & & & \\[-.6ex]
28 & CARROT & 74 & 0.05 & EloRouter & 57 & 0.28 & EloRouter & 47 & 0.09 & EloRouter & 39 & 0.31 & EloRouter & 72 & 0.12 \\
\bottomrule
\end{tabular}
\end{table*}

%% file: sections/setup.tex
\subsection{Metrics}
\label{sec:setup}
\label{sec:settings}
We report tasks solved per 100 test tasks together with the cost per task, both relative to the pool's best model on training tasks; the switching and pool-size analyses use the best model on all tasks instead.
The \emph{oracle}, which takes the cheapest model that solved each task, is known only in hindsight and serves as an upper bound.
A router's rank within a pool is its position by tasks solved, with ties broken by lower cost.
We evaluate 28 routers, grouped by the input they read (Appendix~\ref{app:routers}).

%% file: sections/results.tex
\section{Findings}
\label{sec:results}

\subsection{Router rank depends on the model pool}
\label{sec:findings-pools}

\fid{4.1} \prio{high}{high}{new} \textbf{A router that ranks high in one model pool can rank low in another, while its rank stays about the same across task pools.}
To separate the effect of the model pool from that of the tasks, we rank the 28 routers in every model pool and every task pool (Table~\ref{tab:main}, Figure~\ref{fig:rank}).
On SWE, RouteFM ranks first among OpenAI models but 16th among open-weight models, while RouteLLM-MF climbs from 27th to 5th because the cheap model it favors is weak in the first pool and the best model in the second.
The router order agrees almost as well across task pools as between two random halves of the same tasks, whereas across model pools the rank correlation drops to 0.1--0.2 and the group lines in Figure~\ref{fig:rank} cross.
Benchmarks therefore need to compare routers across many model pools.
\litnote{New as a measurement: no prior work compares the router order across model pools on the same tasks. Prior work only remarks that the ranking depends on the pool~\citep{a2606_07587,a2510_00202}. New here: model pools against task pools, by tasks and by cost, on agentic coding.}

\subsection{Switching away from the best model loses tasks}
\label{sec:findings-switch}

\begin{figure}[t]
\centering
\includegraphics[width=\columnwidth]{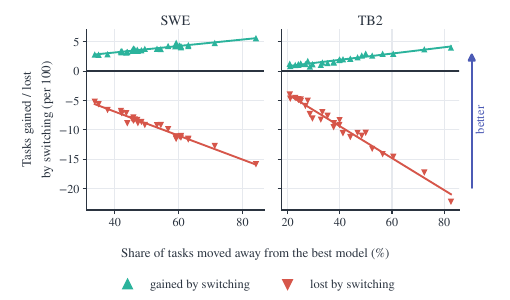}
\caption{Routers that move more tasks away from the best model lose more tasks. Each point is one router, averaged over the pools.}
\label{fig:switch}
\end{figure}

\fid{4.2} \prio{high}{high}{partial} \textbf{Switching away from the best model loses tasks, and the more a router switches, the more it loses.}
To see where routers lose tasks, we compare each pick with the best model's result on the same task (Figure~\ref{fig:switch}).
The mean router moves about half of the tasks away from the best model; per 100 tasks, these switches lose 9 tasks and win back at most 4, and the router still pays more than the best model.
Cheaper picks trade tasks for savings, and pricier picks add cost without solving more tasks.
Each further 10\% of tasks moved away loses about 2 more tasks than it wins back, as the two lines in Figure~\ref{fig:switch} show.
A useful router should therefore leave the best model only when the task gives it a clear reason.
\litnote{Partially new, on single-turn work without cost: against the best fixed model, routers win fewer queries than they lose~\citep{a2608_08265}. New here: agentic tasks, cost, and the link from switch rate to loss across routers.}

\subsection{Routers have not mastered instance-level routing}
\label{sec:findings-mix}

\input{tables/case_mix}

\fid{4.3} \prio{high}{high}{new} \textbf{Routers learn how often to use each model, not which task needs which model.}
A router that used the task text would beat its own picks shuffled across tasks, a control that keeps each model's share but not which task goes where.
Almost none of the 28 routers does; in the DeepSeek pair pool, for example, kNN and its shuffled picks solve the same SWE tasks at the same cost, and both fall below DeepSeek V4 Pro alone (Table~\ref{tab:casemix}).
Most routers rely on two models and often send almost every task to one of them, usually the best.
The tasks do carry a signal, because a model's result on a task repeats in about four out of five reruns, well above chance, but routers cannot read it from the task text.
When SWE and TB2 tasks are mixed, routers learn which benchmark a task comes from and nothing more, since their picks match picks shuffled within each benchmark.

\begin{figure}[t]
\centering
\includegraphics[width=\columnwidth]{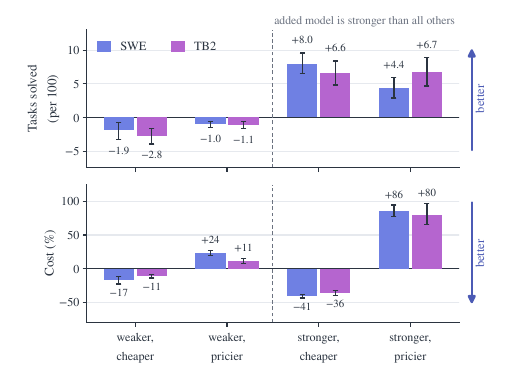}
\caption{Adding a model stronger than every model in the pool raises the router; adding any other model lowers it. Change in tasks solved (top) and cost (bottom) when one model joins a pool.}
\label{fig:addone}
\end{figure}

\subsection{A larger model pool does not always help}
\label{sec:findings-size}

\fid{4.4} \prio{high}{high}{partial} \textbf{A larger model pool helps a router only when the added model is stronger than every model already in the pool; otherwise the router does worse.}
To measure what a router gains from more choices, we add models to a pool one at a time and score the router after each addition (Figure~\ref{fig:addone}).
Adding a model stronger than the rest lifts the router's solve rate by up to 8 points, while adding any other model lowers it by about 2 points and moves the router's cost toward the new model's price.
In six-model pools, the mean router trails the best model by up to 9 points (Figure~\ref{fig:ladders} in Appendix~\ref{app:size}).
A new model mostly gives a router one more way to leave the best model, so adding models is no substitute for a better router.
\litnote{Partially new. The gain from more candidates holds only for a simulated router that copies the oracle with some probability; with real routers the same study finds them below the best model of the set~\citep{a2503_10657}. New here: agentic tasks, cost, and the split by the strength and price of the added model.}

%% file: tables/case_mix.tex
\begin{table}[t]
\centering\scriptsize
\setlength{\tabcolsep}{2.2pt}
\caption{The router picks a mix of models, not the right model for each task. Six SWE test tasks in the DeepSeek pair pool, kNN router. \emph{Same mix}: the router's picks shuffled over the tasks. Purple: DeepSeek V4 Pro; blue: V4 Flash.}
\label{tab:casemix}
\newcommand{\pro}{\cellcolor{poolA}Pro}\newcommand{\fla}{\cellcolor{poolB}Flash}\newcommand{\ok}{\textcolor{okc}{\cmark}}\newcommand{\no}{\textcolor{noc}{\xmark}}
\begin{tabular}{@{}lcccccc@{}}
\toprule
 & \multicolumn{2}{c}{Router} & \multicolumn{2}{c}{Same mix} & \multicolumn{2}{c}{Oracle} \\
\cmidrule(lr){2-3}\cmidrule(lr){4-5}\cmidrule(lr){6-7}
Task & Model & Solved, \$ & Model & Solved, \$ & Model & Solved, \$ \\
\midrule
django-15128 & \pro{} & \ok{} 0.34 & \pro{} & \ok{} 0.34 & \fla{} & \ok{} 0.05 \\
seaborn-3069 & \fla{} & \no{} 0.05 & \pro{} & \ok{} 0.28 & \pro{} & \ok{} 0.28 \\
xarray-6599 & \pro{} & \ok{} 0.51 & \pro{} & \ok{} 0.51 & \pro{} & \ok{} 0.51 \\
scikit-learn-12973 & \fla{} & \ok{} 0.01 & \pro{} & \no{} 0.07 & \fla{} & \ok{} 0.01 \\
scikit-learn-25102 & \pro{} & \ok{} 0.37 & \fla{} & \ok{} 0.14 & \fla{} & \ok{} 0.14 \\
sympy-18199 & \pro{} & \no{} 0.08 & \fla{} & \no{} 0.02 & \fla{} & \no{} 0.02 \\
\midrule
Total & & 4/6, 1.36 & & 4/6, 1.36 & & 5/6, 1.02 \\
\bottomrule
\end{tabular}
\end{table}

%% file: sections/conclusion.tex
\section{Conclusion}
\label{sec:conclusion}

A router's result belongs to the pool it is measured on, so benchmarks should report routers across many pools, with tasks solved and cost side by side.
Today's routers mostly learn how often to use each model rather than which task needs which model.
Routers that read what a task needs remain the open problem that \ours makes measurable.

%% file: sections/appendix_short.tex
\section{Extended Related Work}
\label{app:related}

\paragraph{Routing methods and headroom.}
A router chooses a model for each query, from the query text, from model descriptions, or from a cheaper model's answer, as in cascades~\citep{a2305_05176,a2406_18665,a2502_08773,a2506_09033,a2410_10347}; it reads the query through an embedding, a fine-tuned encoder or an LLM, learns online from feedback, or ignores the query.
Headroom analyses find that many routers converge to a narrow band far below the oracle~\citep{a2606_07587,a2609_17306}, and that part of the measured gap to the oracle stems from evaluation artifacts~\citep{a2605_07395}.
We cover all of these router inputs and ask the same question on agentic coding, where cost and tasks solved both come from real runs.

\paragraph{Dynamic classifier selection.}
Choosing one model per input from its accuracy on similar inputs is the idea of dynamic classifier selection~\citep{woods1997dcs,ko2008knora}.
That work met the same difficulty: dynamic selection does better than the single best classifier in only about 60\% of the reported comparisons~\citep{britto2014dynamic}.
Ensembles that run several models on each input and combine their outputs would multiply the cost of an agent run, so we compare routers only with single models.

\paragraph{Agentic routing and evaluation reliability.}
For coding agents, TwinRouterBench evaluates routing at every model call of an agent run~\citep{a2605_18859}, and in one scouting system the handoff, not the routing decision, carries the saving~\citep{a2608_04804}.
An agent-based router reports a gain over the best single model on DeepSWE~\citep{a2610_27822}, and routing from the issue text alone hits an error floor that a short trajectory prefix can lower~\citep{a2607_00053}.
Separately, repeated runs show that single-run agent evaluation misranks models~\citep{a2602_11619}.
We connect the two lines: \emph{we choose every router and baseline on training tasks and score it on other tasks}.
We compare each router with the best model of each pool rather than with a fixed premium model.

\section{Task and Model Pools}
\label{app:pools}

\input{tables/pool_list}

\section{Routers and Implementation}
\label{app:routers}

\paragraph{Routers.}
We run 28 routers, grouped by what they read.
Task embedding trained on our runs (14): kNN, LogReg, MLP, SVM, RF, MF, SW, UniRoute, UniRoute-learned, Avengers-Pro, Avengers-Pro-released, CARROT, RouterDC, GraphRouter.
Released encoder trained on our runs (4): OmniRouter, IRT-Router, RouteFM, SaveRouter.
Released scorer that never sees our runs (3): RouteLLM-BERT, RouteLLM-MF, P2L.
LLM that reads the task (1): Arch-Router.
Online feedback (4): CRB-kNN, CRB-LinTS, CRB-LinUCB, LinUCB.
No task input (2): EloRouter, Thompson sampling.
Routers use no cost weight.

\paragraph{Implementation details.}
SWE runs use OpenHands with at most 100 steps, and TB2 runs use Harbor with mini-swe-agent.
Cost counts prompt caching at each vendor's official cache price.

\section{Larger Model Pools}
\label{app:size}

\begin{figure}[h]
\centering
\includegraphics[width=0.9\columnwidth]{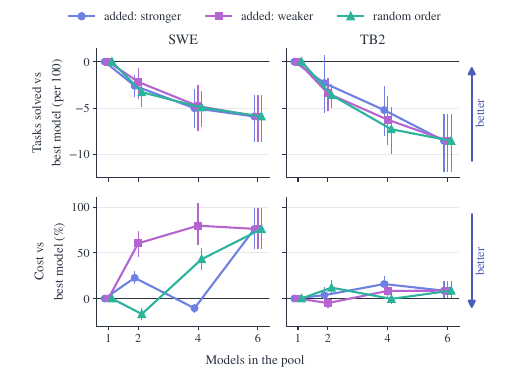}
\caption{Pools grown one model at a time, against the pool's best model.}
\label{fig:ladders}
\end{figure}

\section{Robustness of the Findings}
\label{app:robust}

We check the four findings against the size of the training split and against run-to-run noise.
For speed, we use 12 routers, two or three per input group (kNN, RouterDC, GraphRouter; SaveRouter, IRT-Router; RouteLLM-MF, P2L; Arch-Router; LinUCB, CRB-kNN; EloRouter, Thompson sampling).
On the 20\% split, they trail best-on-train by 2.9 (SWE) and 5.1 (TB2) tasks per 100, close to the 2.6 and 4.5 of all 28 routers.

\paragraph{More training tasks do not close the gap.}
We train on 10\% to 80\% of the tasks and score every size on the same test tasks (Table~\ref{tab:split}).
Routers improve with more training tasks, but best-on-train improves more, because it finds the pool's best model more often (SWE: 59\% of splits at 10\%, 89\% at 80\%; TB2: 62\%, 99.5\%).
Routers stay within half a task of the shuffled control at every size on SWE, and within 0.6 on TB2.
The standard deviation of the gap over the ten splits is 0.9 to 1.6 tasks.

\begin{table}[h]
\centering
\small
\begin{tabular}{rcccc}
\toprule
& \multicolumn{2}{c}{SWE} & \multicolumn{2}{c}{TB2} \\
\cmidrule(lr){2-3}\cmidrule(lr){4-5}
Train & vs best & vs shuffle & vs best & vs shuffle \\
\midrule
10\% & $-2.3$ & $-0.1$ & $-2.0$ & $+0.1$ \\
20\% & $-2.8$ & $-0.1$ & $-5.3$ & $+0.1$ \\
50\% & $-3.5$ & $-0.4$ & $-5.5$ & $+0.5$ \\
80\% & $-3.2$ & $-0.1$ & $-5.5$ & $+0.6$ \\
\bottomrule
\end{tabular}
\caption{Training split size. Tasks per 100 test tasks, mean over 12 routers, 19 pools and 10 splits; \emph{best} = best-on-train, \emph{shuffle} = the same model usage with the tasks shuffled.}
\label{tab:split}
\end{table}

\paragraph{The findings hold under rerun noise.}
Five SWE models and six TB2 models were run three times; 23\% (SWE) and 19\% (TB2) of their task outcomes change between runs.
With a random run drawn for each of their cells (100 draws), all four findings hold in every draw.
For every other model, we simulate the same flip rate, placing flips where a logistic model of task difficulty and model strength is least certain, and keep each model's solve rate.
Over 100 draws, finding 1 holds in 93\% (SWE) and 100\% (TB2) of them, finding 2 in 80\% and 92\% (the gap is negative in every draw, but not always significant), finding 3 in 100\% and 99\%, and finding 4 in 100\% of them.
Router pairs within one task of each other swap order in about a third of the draws, so we do not rank close routers inside one pool.

%% file: tables/pool_list.tex
\begin{table}[h]
\centering\scriptsize
\setlength{\tabcolsep}{4pt}
\caption{Task pools and the five main model pools.}
\label{tab:pools}
\begin{tabular}{@{}ll@{}}
\toprule
Task pool & Tasks are cut into \\
\midrule
Difficulty & hard / not hard \\
Issue length & short issue / long issue \\
Agent steps & few steps / many steps \\
Expert time & $\leq$ 1\,h / $>$ 1\,h \\
\midrule
Model pool & What it is \\
\midrule
OpenAI & one provider \\
Frontier & the best models of several providers \\
Open-weight & the best open-weight models \\
Budget & cheap models only \\
Local & models we host ourselves \\
\bottomrule
\end{tabular}
\end{table}

%% file: main.bbl
\begin{thebibliography}{25}
\providecommand{\natexlab}[1]{#1}

\bibitem[{Bai et~al.(2026)Bai, Huang, Wang, Sun, Mihalcea, Brynjolfsson,
  Pentland, and Pei}]{a2604_22750}
Bai, L.; Huang, Z.; Wang, X.; Sun, J.; Mihalcea, R.; Brynjolfsson, E.;
  Pentland, A.; and Pei, J. 2026.
\newblock {How Do AI Agents Spend Your Money? Analyzing and Predicting Token
  Consumption in Agentic Coding Tasks}.
\newblock \emph{arXiv preprint arXiv:2604.22750}.

\bibitem[{Bhola et~al.(2026)Bhola, Krishnan, NS, and Jaglan}]{a2608_04804}
Bhola, I.; Krishnan, A.; NS, M.; and Jaglan, D. 2026.
\newblock {Scrouting: Cost-Aware Routing of Coding Agents by Scouting the
  Repository First}.
\newblock \emph{arXiv preprint arXiv:2608.04804}.

\bibitem[{{Britto Jr.}, Sabourin, and Oliveira(2014)}]{britto2014dynamic}
{Britto Jr.}, A.~S.; Sabourin, R.; and Oliveira, L. E.~S. 2014.
\newblock {Dynamic Selection of Classifiers---A Comprehensive Review}.
\newblock \emph{Pattern Recognition}, 47(11): 3665--3680.

\bibitem[{Chen, Zaharia, and Zou(2023)}]{a2305_05176}
Chen, L.; Zaharia, M.; and Zou, J. 2023.
\newblock {FrugalGPT: How to Use Large Language Models While Reducing Cost and
  Improving Performance}.
\newblock \emph{arXiv preprint arXiv:2305.05176}.

\bibitem[{Dekoninck, Baader, and Vechev(2024)}]{a2410_10347}
Dekoninck, J.; Baader, M.; and Vechev, M. 2024.
\newblock {A Unified Approach to Routing and Cascading for LLMs}.
\newblock \emph{arXiv preprint arXiv:2410.10347}.

\bibitem[{Feng et~al.(2026)Feng, Yu, Zhang, Dai, Yuan, Lei, Zhang, Zhu, Yue,
  Xuan, Liu, and You}]{a2608_06867}
Feng, T.; Yu, F.; Zhang, H.; Dai, Z.; Yuan, L.; Lei, Z.; Zhang, W.; Zhu, K.;
  Yue, H.; Xuan, K.; Liu, G.; and You, J. 2026.
\newblock {LLMRouter: Unified Infrastructure for Developing, Evaluating, and
  Deploying LLM Routers}.
\newblock \emph{arXiv preprint arXiv:2608.06867}.

\bibitem[{Garg and Sagtani(2026)}]{a2605_07395}
Garg, S.; and Sagtani, A. 2026.
\newblock {Unsolvability Ceiling in Multi-LLM Routing: An Empirical Study of
  Evaluation Artifacts}.
\newblock \emph{arXiv preprint arXiv:2605.07395}.

\bibitem[{Hu et~al.(2024)Hu, Bieker, Li, Jiang, Keigwin, Ranganath, Keutzer,
  and Upadhyay}]{a2403_12031}
Hu, Q.~J.; Bieker, J.; Li, X.; Jiang, N.; Keigwin, B.; Ranganath, G.; Keutzer,
  K.; and Upadhyay, S.~K. 2024.
\newblock {RouterBench: A Benchmark for Multi-LLM Routing System}.
\newblock \emph{arXiv preprint arXiv:2403.12031}.

\bibitem[{Huang et~al.(2025)Huang, Ling, Lin, Chen, Zhong, Wu, and
  Lin}]{a2503_10657}
Huang, Z.; Ling, G.; Lin, Y.; Chen, Y.; Zhong, S.; Wu, H.; and Lin, L. 2025.
\newblock {RouterEval: A Comprehensive Benchmark for Routing LLMs to Explore
  Model-level Scaling Up in LLMs}.
\newblock \emph{arXiv preprint arXiv:2503.10657}.

\bibitem[{Jitkrittum et~al.(2025)Jitkrittum, Narasimhan, Rawat, Juneja, Wang,
  Wang, Go, Lee, Shenoy, Panigrahy, Menon, and Kumar}]{a2502_08773}
Jitkrittum, W.; Narasimhan, H.; Rawat, A.~S.; Juneja, J.; Wang, C.; Wang, Z.;
  Go, A.; Lee, C.-Y.; Shenoy, P.; Panigrahy, R.; Menon, A.~K.; and Kumar, S.
  2025.
\newblock {Universal Model Routing for Efficient LLM Inference}.
\newblock \emph{arXiv preprint arXiv:2502.08773}.

\bibitem[{Ko, Sabourin, and {Britto Jr.}(2008)}]{ko2008knora}
Ko, A. H.~R.; Sabourin, R.; and {Britto Jr.}, A.~S. 2008.
\newblock {From Dynamic Classifier Selection to Dynamic Ensemble Selection}.
\newblock \emph{Pattern Recognition}, 41(5): 1718--1731.

\bibitem[{Lai, Hu, and Ye(2026)}]{a2606_18774}
Lai, G.; Hu, H.; and Ye, H.-J. 2026.
\newblock {RouteJudge: An Open Platform for Reproducible and Preference-Aware
  LLM Routing}.
\newblock \emph{arXiv preprint arXiv:2606.18774}.

\bibitem[{Li et~al.(2026)Li, Zhang, Guo, Wang, Tang, Zhang, Chen, Qi, Ye, Bai,
  Wang, and Hu}]{a2601_07206}
Li, H.; Zhang, Y.; Guo, Z.; Wang, C.; Tang, S.; Zhang, Q.; Chen, Y.; Qi, B.;
  Ye, P.; Bai, L.; Wang, Z.; and Hu, S. 2026.
\newblock {LLMRouterBench: A Massive Benchmark and Unified Framework for LLM
  Routing}.
\newblock \emph{arXiv preprint arXiv:2601.07206}.

\bibitem[{Lu et~al.(2025)Lu, Liu, Yuan, Cui, Zhang, Liu, and
  Xing}]{a2510_00202}
Lu, Y.; Liu, R.; Yuan, J.; Cui, X.; Zhang, S.; Liu, H.; and Xing, J. 2025.
\newblock {RouterArena: An Open Platform for Comprehensive Comparison of LLM
  Routers}.
\newblock \emph{arXiv preprint arXiv:2510.00202}.

\bibitem[{Lu et~al.(2026)Lu, Zhang, Zhang, Yu, Wang, Chen, and
  Xing}]{a2606_07587}
Lu, Y.; Zhang, Q.; Zhang, S.; Yu, Z.; Wang, Z.; Chen, H.; and Xing, J. 2026.
\newblock {The Routing Plateau: Understanding the Accuracy Limits of LLM
  Routers}.
\newblock \emph{arXiv preprint arXiv:2606.07587}.

\bibitem[{Marjanović et~al.(2026)Marjanović, Xu, Laptev, Nalbandyan,
  Arakelyan, and Bakhaturina}]{a2609_17306}
Marjanović, S.~V.; Xu, J.; Laptev, A.; Nalbandyan, G.; Arakelyan, E.; and
  Bakhaturina, E. 2026.
\newblock {Mo' Models, Mo' Problems: How to best select model pools when
  designing Multi-Agent Systems}.
\newblock \emph{arXiv preprint arXiv:2609.17306}.

\bibitem[{Mehta(2026)}]{a2602_11619}
Mehta, A. 2026.
\newblock {When Agents Disagree With Themselves: Behavioral Consistency as an
  Uncertainty Signal for LLM Agents}.
\newblock \emph{arXiv preprint arXiv:2602.11619}.

\bibitem[{Ong et~al.(2024)Ong, Almahairi, Wu, Chiang, Wu, Gonzalez, Kadous, and
  Stoica}]{a2406_18665}
Ong, I.; Almahairi, A.; Wu, V.; Chiang, W.-L.; Wu, T.; Gonzalez, J.~E.; Kadous,
  M.~W.; and Stoica, I. 2024.
\newblock {RouteLLM: Learning to Route LLMs with Preference Data}.
\newblock \emph{arXiv preprint arXiv:2406.18665}.

\bibitem[{Rezaei and Parsa(2026)}]{a2610_27822}
Rezaei, A.; and Parsa, P. 2026.
\newblock {COMPASS: Routing via Capability-Oriented Model Profiling with
  Adaptive Search, Selection, and Tool Use}.
\newblock \emph{arXiv preprint arXiv:2610.27822}.

\bibitem[{Son et~al.(2026)Son, Yoon, Tang, Wang, Wolf, and
  Bogunovic}]{a2607_00053}
Son, S.; Yoon, S.; Tang, J.; Wang, S.; Wolf, L.; and Bogunovic, I. 2026.
\newblock {SWE-Router: Routing in Multi-turn Agentic Software Engineering
  Tasks}.
\newblock \emph{arXiv preprint arXiv:2607.00053}.

\bibitem[{Woods, Kegelmeyer, and Bowyer(1997)}]{woods1997dcs}
Woods, K.; Kegelmeyer, W.~P.; and Bowyer, K. 1997.
\newblock {Combination of Multiple Classifiers Using Local Accuracy Estimates}.
\newblock \emph{IEEE Transactions on Pattern Analysis and Machine
  Intelligence}, 19(4): 405--410.

\bibitem[{Yang et~al.(2026)Yang, Chen, Yang, Feng, Xing, Guo, Yao, Han, Li,
  Wang, Gao, Wang, Xiao, Yang, Tian, Ai, Yang, and Shi}]{a2605_18859}
Yang, P.; Chen, W.; Yang, T.; Feng, P.; Xing, J.; Guo, W.; Yao, Y.; Han, Y.;
  Li, H.; Wang, X.; Gao, Y.; Wang, Z.; Xiao, J.; Yang, A.; Tian, L.; Ai, L.;
  Yang, E.; and Shi, T. 2026.
\newblock {TwinRouterBench: Fast Static and Live Dynamic Evaluation for
  Realistic Agentic LLM Routing}.
\newblock \emph{arXiv preprint arXiv:2605.18859}.

\bibitem[{Zhang, Feng, and You(2025)}]{a2506_09033}
Zhang, H.; Feng, T.; and You, J. 2025.
\newblock {Router-R1: Teaching LLMs Multi-Round Routing and Aggregation via
  Reinforcement Learning}.
\newblock \emph{arXiv preprint arXiv:2506.09033}.

\bibitem[{Zhou et~al.(2026)Zhou, Tang, Ma, Tang, Han, Wan, Meng, Wang, Zhuang,
  Zhao, and You}]{a2606_22902}
Zhou, P.; Tang, Z.; Ma, Y.; Tang, J.; Han, Y.; Wan, Z.; Meng, F.; Wang, W.;
  Zhuang, B.; Zhao, W.; and You, Y. 2026.
\newblock {Agent-as-a-Router: Agentic Model Routing for Coding Tasks}.
\newblock \emph{arXiv preprint arXiv:2606.22902}.

\bibitem[{Zhuang et~al.(2024)Zhuang, Wu, Wen, Li, Jiao, and
  Ramchandran}]{a2410_02223}
Zhuang, R.; Wu, T.; Wen, Z.; Li, A.; Jiao, J.; and Ramchandran, K. 2024.
\newblock {EmbedLLM: Learning Compact Representations of Large Language
  Models}.
\newblock \emph{arXiv preprint arXiv:2410.02223}.

\end{thebibliography}
